\documentclass[10pt,twocolumn,letterpaper]{article}
\usepackage[width=6.875in,height=8.875in,top=0.95in,columnsep=0.3125in]{geometry}
\usepackage{times,graphicx,amsmath,amssymb,booktabs,xspace}
\usepackage[table,dvipsnames]{xcolor}
\usepackage[numbers,sort&compress]{natbib}
\usepackage[font=small,labelsep=period]{caption}
\usepackage[font=footnotesize]{subcaption}
\usepackage[inline,shortlabels]{enumitem}
\usepackage{xurl}
\usepackage[most]{tcolorbox}
\usepackage{arydshln,multirow,algorithm,algpseudocode}
\definecolor{linkblue}{rgb}{0.21,0.49,0.74}
\usepackage[breaklinks,colorlinks,allcolors=linkblue]{hyperref}
\usepackage[capitalize]{cleveref}
\newcommand{\modelicon}[1]{%
  \makebox[1.35em][c]{%
    \raisebox{-0.15em}{%
      \includegraphics[width=1.05em,height=1.05em,keepaspectratio]{fig/icon/#1}%
    }%
  }\hspace{0.25em}%
}

\newlength\savewidth
\newcommand{\tablestyle}[2]{\setlength{\tabcolsep}{#1}\renewcommand{\arraystretch}{#2}\centering\normalsize}
\renewcommand{\paragraph}[1]{\vspace{1.25mm}\noindent\textbf{#1}}

\newcommand{\papertitle}{FoamRSI: Dual-level Harness Evolution for Agentic CFD\\ Simulation in OpenFOAM}
\title{\bfseries\Large\papertitle}
\author{%
  Haobin Li\textsuperscript{1}\quad Zhichao Huang\textsuperscript{1}\quad Liang Jiang\textsuperscript{2}\quad
  Zhenyu Huang\textsuperscript{1}\quad Mouxing Yang\textsuperscript{1}\quad Xi Peng\textsuperscript{1}\\[6pt]
  {\normalsize \textsuperscript{1}Sichuan University\qquad \textsuperscript{2}Independent Researchers}%
}
\hypersetup{pdfauthor={Haobin Li, Zhichao Huang, Liang Jiang, Zhenyu Huang, Mouxing Yang, Xi Peng}}

\date{}
\hypersetup{pdftitle={\papertitle}}
\begin{document}
\maketitle
\begin{abstract}
Computational Fluid Dynamics (CFD) simulations are central to numerous industrial applications, yet involve complex workflows that demand substantial domain expertise.
To lower this barrier, large language models (LLMs) equipped with general harnesses, \textit{e.g.}, Claude Code and Codex, have emerged as a promising paradigm.
However, the lack of CFD-oriented knowledge and the complexity of CFD procedures limit the direct extension of existing general harnesses to CFD scenarios.
As a remedy, we study a practical yet less-explored research problem, \textit{i.e.}, adapting general harnesses to CFD scenarios through recursive self-improvement (RSI), which continuously accumulates CFD-oriented knowledge from practical execution and thus facilitates resolution of CFD tasks.
To this end, we reveal two core observations in CFD scenarios: i) domain and software knowledge provide complementary guidance for task success; ii) execution trajectories share recurring and error-prone operation sequences.
Motivated by this, we propose a novel recursive self-improvement method, dubbed FoamRSI.
Specifically, FoamRSI first distills domain and software knowledge from reference cases through hierarchical skill induction.
After that, a dual-level recursive evolution mechanism exploits execution experience to simultaneously refine skills and develop reusable tools through iterative reflection and consolidation.
Extensive experiments demonstrate that FoamRSI outperforms existing general-purpose and specialized harnesses across different LLMs.
The code is available at \url{https://github.com/XLearning-SCU/FoamRSI}.
\end{abstract}

\begin{figure}[t]
    \centering
    \includegraphics[width=\linewidth]{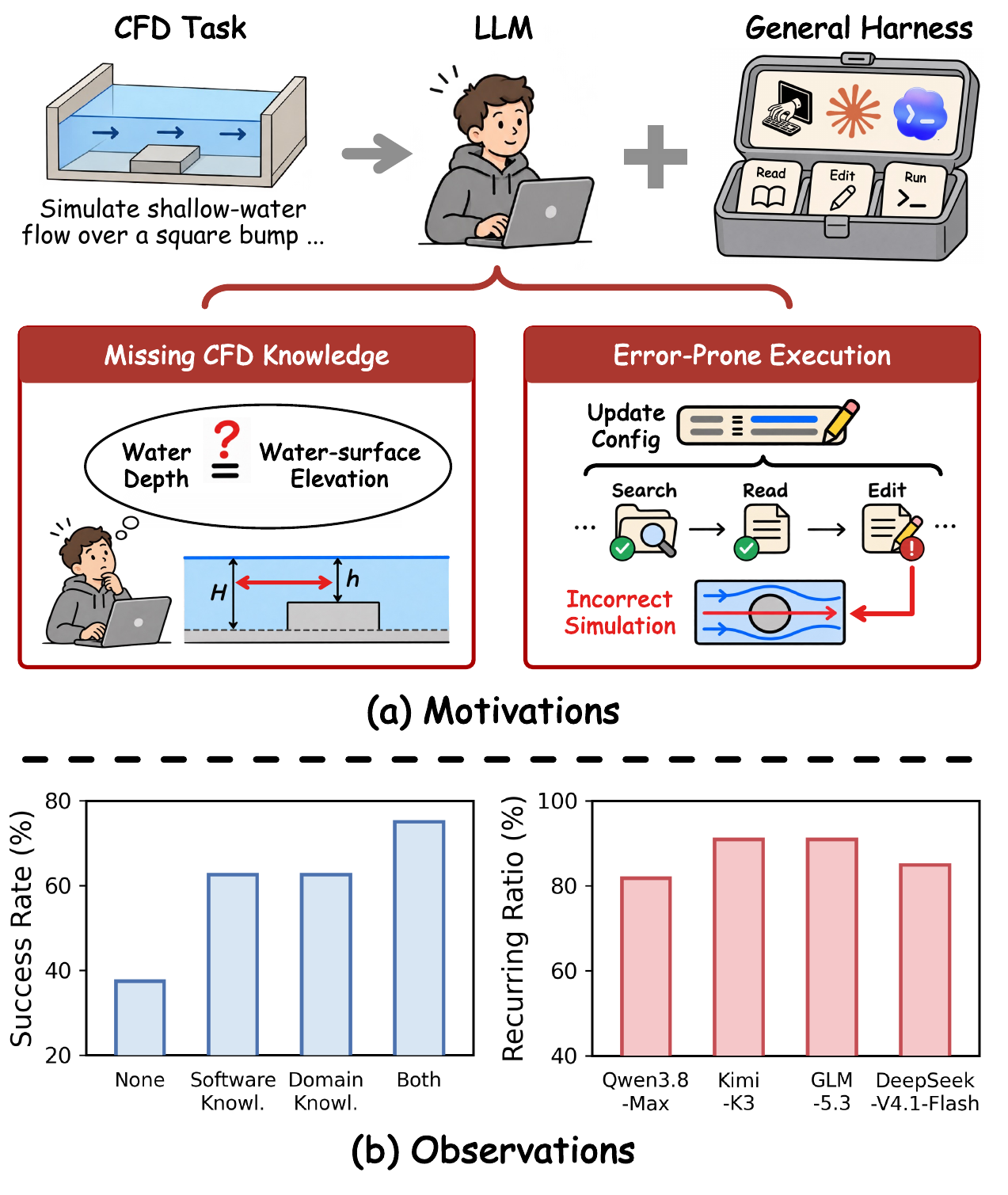}
    \caption{(a) \textbf{Motivations:} for a given CFD task, LLM could use general harnesses to invoke diverse tools, \textit{e.g.}, file reading, code editing, and command execution. However, existing general harnesses lack CFD-oriented knowledge and struggle to execute complex CFD procedures, thereby hindering resolution for CFD tasks. (b) \textbf{Observations:} we conduct experiments by introducing software and domain knowledge and analyzing behavioral patterns across execution trajectories. The results reveal that i) both software and domain knowledge could facilitate task success; ii) trajectories of various CFD tasks share recurring tool sequences, suggesting the potential to consolidate these sequences into reusable tools for more reliable execution.}
    \label{fig:motivation}
\end{figure}

\section{Introduction}
\label{sec:intro}

Computational fluid dynamics (CFD)~\cite{blazek2015computational} aims to simulate complex fluid phenomena via numerical software such as OpenFOAM~\cite{weller1998tensorial}, supporting diverse real-world applications in aerospace engineering~\cite{mani2023perspective}, energy systems~\cite{iranzo2019cfd}, and automotive manufacturing~\cite{automotive_manufacturing}.
However, conducting CFD simulations typically involves a series of complex software operations, including mesh generation, boundary condition specification, and solver configuration, which impose stringent demands on both software proficiency and domain expertise.
To lower this barrier, a promising solution is to equip large language models (LLMs) with general agent harnesses~\cite{chen2024metaopenfoam,yue2026foam}, \textit{e.g.}, Claude Code~\cite{anthropic2025claudecode} and Codex~\cite{openai2025codex}, which endow LLMs with the ability to autonomously complete CFD simulation tasks.
Specifically, general harnesses expose general-purpose toolsets for LLMs to inspect tutorial repositories, edit configuration files, invoke solvers, and so on~\cite{wang2024executable}, thereby facilitating the automation of complex CFD workflows.

Although existing general harnesses have achieved great success in traditional software scenarios~\cite{jimenez2024swe,yang2024swe,wang2025openhands,zhang2024autocoderover}, as illustrated in Fig.~\ref{fig:motivation}(a), simply employing them to automate CFD still yields suboptimal performance due to the following fundamental bottlenecks.
On the one hand, resolving CFD tasks relies on specialized domain and software knowledge, whereas existing general harnesses provide limited CFD-oriented guidance.
For example, LLMs might struggle to grasp the physical meaning of simulation parameters, leading to invalid solver or boundary configurations in OpenFOAM.
On the other hand, for general harnesses, a complex CFD procedure typically involves multiple coupled steps executed via step-by-step tool invocations, making the whole procedure highly prone to step-wise failures.
For instance, field initialization requires bash calls for file inspection, configuration editing, and utility execution, where an error in any single call would propagate and then corrupt the entire setup.
To remedy this, a simple approach is to manually tailor the CFD-oriented harness with domain experts, thereby introducing specialized knowledge and predefined workflows to guide task execution.
However, such a human-driven approach is labor-intensive, requiring substantial domain expertise and engineering effort.
More importantly, even carefully handcrafted workflows and tools might misalign with the interaction patterns of existing LLMs, as most LLMs are predominantly post-trained on general harnesses rather than custom-designed ones.

Instead of laboriously handcrafting harnesses, we pose a more fundamental research question: \textit{can a general harness autonomously acquire requisite knowledge and progressively evolve itself for CFD scenarios?}
Intuitively, such a recursive self-improvement (RSI) paradigm not only reduces reliance on manual engineering, but also mitigates the misalignment between harnesses and existing LLMs through practical execution.
To facilitate RSI in CFD scenarios, we reveal two core observations in Fig.~\ref{fig:motivation}(b):
i) \textbf{Knowledge Gain}: incorporating domain and software knowledge into the general harness substantially improves task success, suggesting that knowledge accumulation could encourage the resolution of CFD tasks;
ii) \textbf{Recurring Execution}: trajectories across various CFD tasks share recurring operation sequences, paving the way to guarantee execution reliability through consolidating common sequences into reusable tools.

Based on the above observations, we propose FoamRSI, an RSI framework that progressively develops CFD-oriented harnesses by co-evolving skills and agent tools.
Specifically, FoamRSI first introduces a hierarchical skill induction mechanism to distill domain-specific knowledge from reference cases and then consolidate shared software knowledge into a general skill, thereby providing reusable guidance for CFD tasks.
Beyond the initialization of skills, we introduce a novel dual-level recursive evolution mechanism that progressively refines the CFD-oriented harness during practical execution.
In brief, FoamRSI continuously acquires experience from successful and failed execution trajectories, which facilitates the refinement of skills and the consolidation of recurring or error-prone operations.
After that, a coordination agent is employed to align the evolved skills and tools before subsequent execution, thus guaranteeing consistency between skill instructions and tool interfaces.

In summary, the major contributions and novelties of this work are given as follows.
\begin{itemize}
    \item We study a practical and less-explored research problem, \textit{i.e.}, adapting general harness to CFD scenarios via recursive self-improvement, thus mitigating reliance on labor-intensive designs and misalignment between harnesses and LLMs.
    \item To facilitate RSI in CFD scenarios, we reveal two core observations, which not only highlight the importance of domain and software knowledge, but also pose the potential to improve execution reliability through operation consolidation.
    \item We propose a novel dual-level recursive evolution method, which initializes skills through hierarchical induction and continuously refines skills and agent tools through recursive evolution, thereby accumulating CFD-oriented knowledge and improving task resolution performance.
    \item Extensive experiments demonstrate that the proposed FoamRSI significantly outperforms both general and specialized harnesses across various state-of-the-art LLMs, verifying the effectiveness and generalization of the evolved harness.
\end{itemize}

\section{Related Work}
\label{sec:related}

In this section, we provide a brief review of two topics highly related to this work, including agent harnesses and recursive self-improvement.

\subsection{Agent Harnesses}

Agent harnesses aim to equip LLMs with the capabilities to invoke tools~\cite{schick2023toolformer,qin2024toolllm,patil2024gorilla} for resolving complex tasks, which typically involve acquiring information and taking actions in environments through multi-turn interactions~\cite{yao2022react,liu2024agentbench}.
According to the application scope, existing harnesses could be broadly grouped into two categories:
i) general harness~\cite{xia2025demystifying}, which provides commonly used tools, \textit{e.g.}, shell execution, to support adaptation to diverse downstream tasks;
ii) CFD-oriented harness~\cite{pandey2501openfoamgpt,dong2025fine,xu2025cfdagent,fan2026chatcfd,feng2026openfoamgpt}, which introduces external case libraries and corresponding retrievers to acquire relevant knowledge for each task.

However, both general and specialized harnesses have limitations in automated CFD scenarios~\cite{wang2025status}.
On the one hand, general harnesses lack CFD-oriented knowledge that is indispensable for resolving CFD tasks.
On the other hand, the retrievers in specialized harnesses not only incur additional overhead, but also make task success highly dependent on retrieval accuracy.
Moreover, specialized harnesses are manually crafted without explicit alignment with existing LLMs, thus struggling to achieve better task resolution than general harnesses.

\subsection{Recursive Self-Improvement}

Recursive self-improvement (RSI) aims to enable AI systems to design and refine their own components~\cite{zhang2026darwin,hu2025automated}, thereby improving their capabilities and supporting continuous self-improvement.
According to the components being evolved, existing RSI methods could be broadly grouped into two categories:
i) model evolution, which updates model parameters and improves task-solving capabilities through self-training or reinforcement learning;
ii) harness evolution, which continuously refines the selected component, \textit{e.g.}, prompts or workflows, through execution trajectories and evaluation feedback~\cite{zhang2025aflow,khattab2024dspy,agrawal2026gepa,fernando2023promptbreeder}.

To the best of our knowledge, this paper could be one of the first works to explore RSI for CFD scenarios, with two major differences:
i) our method distills knowledge from both reference case libraries and execution trajectories~\cite{zhao2024expel,wang2023voyager,fu2024autoguide,suzgun2026dynamic,zhang2026agentic}, which enables more comprehensive integration of CFD-oriented knowledge and execution experience;
ii) most existing harness evolution methods focus on optimizing individual component~\cite{zheng2025skillweaver,xia2026skillrl}, whereas FoamRSI co-evolves both skills and agent tools, offering new insights into coordinated harness evolution.

\section{Method}
\label{sec:method}

In this section, we introduce the proposed FoamRSI for developing CFD-oriented harnesses through recursive self-improvement.
In Section~\ref{sec:problem_formulation}, we present the problem formulation of automated CFD tasks.
In Section~\ref{sec:hierarchical_skill_induction}, we elaborate on hierarchical skill induction to acquire domain and software knowledge from reference cases.
In Section~\ref{sec:recursive_evolution}, we introduce dual-level recursive evolution to collaboratively refine skills and agent tools through practical execution.

\begin{figure*}[t]
    \centering
    \includegraphics[width=1.0\linewidth]{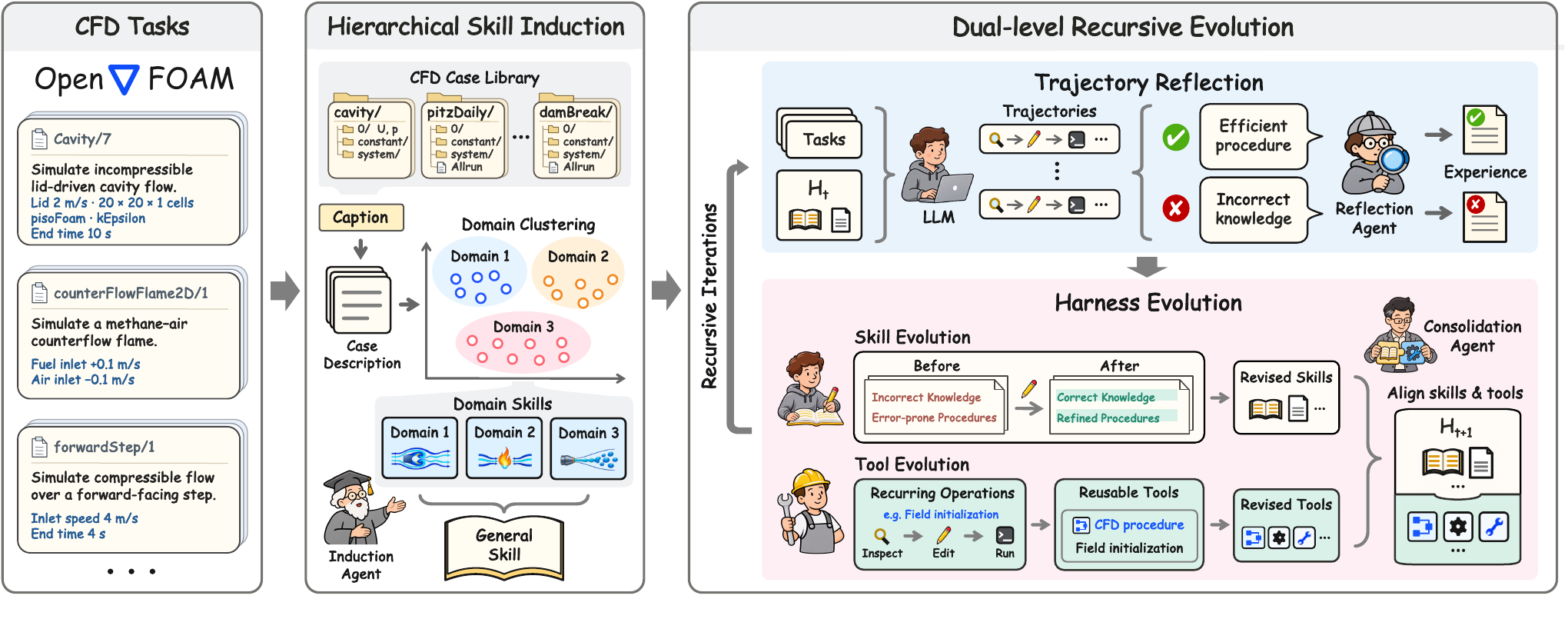}
    \caption{Overview of our method FoamRSI, which consists of two main modules: i) hierarchical skill induction generates case captions using an LLM and clusters reference cases using caption embeddings and Louvain community detection. It then distills domain skills from each cluster and induces shared software knowledge into a general skill. ii) dual-level recursive evolution reflects on successful and failed execution trajectories to refine skills and tools, followed by coordinated consolidation. During evaluation, the evolved harness guides LLMs in solving CFD tasks.}
    \label{fig:framework}
\end{figure*}

\subsection{Problem Formulation}
\label{sec:problem_formulation}

Let $x_i=(e_i,q_i)$ denote a CFD task, where $e_i$ represents the simulation environment and $q_i$ specifies the physical problem and simulation requirements.
For a given task $x_i$, the evaluated LLM $\mathcal{L}$ adopts harness $H$ to generate simulation artifacts $\mathcal{L}(x_i,H)$ that satisfy the requirements $q_i$, which typically involves multiple interaction turns with the simulation environment $e_i$.
To evaluate the effectiveness of the generated artifacts, we adopt the official evaluation protocol in FoamBench, and the corresponding outcome is defined as
\begin{equation}
    y_i=P_i\!\left(\mathcal{L}(x_i,H),\ o_i\right)\in\{0,1\},
    \label{eq:success_outcome}
\end{equation}
where $o_i$ denotes the reference artifacts, $P_i(\cdot,\cdot)=1$ if execution succeeds and the resulting fields achieve NMSE $\leq 10\%$ against the reference fields in $o_i$, and $0$ otherwise.

However, existing general harnesses lack the domain and software knowledge indispensable for resolving CFD tasks, while specialized harnesses require substantial manual engineering and might misalign with the interaction patterns of modern LLMs.
To address these limitations, we propose FoamRSI, a framework that progressively adapts a general harness to CFD scenarios via recursive self-improvement (RSI). As shown in Figure~\ref{fig:framework}, FoamRSI first distills domain and software knowledge through hierarchical skill induction, and then refines skills and agent tools via dual-level recursive evolution, thereby accumulating CFD-oriented knowledge and improving resolution performance.
In the following, we will elaborate on each of them.

\subsection{Hierarchical Skill Induction}
\label{sec:hierarchical_skill_induction}
As discussed in Introduction, the potential absence of domain and software knowledge would hinder existing general harnesses from resolving complex CFD tasks.
To remedy this, recent studies have introduced CFD case libraries and employed retrievers~\cite{lewis2020retrieval,karpukhin2020dense} to select relevant cases for individual tasks.
However, such a paradigm would inevitably incur external retrieval overhead, while limited case coverage and inaccurate retrieval could severely degrade task performance.

Motivated by this, we propose a novel hierarchical skill induction mechanism, which acquires and induces CFD-oriented software and domain knowledge from reference cases~\cite{honovich2023instruction}.
Specifically, let $\mathcal{B}$ denote the reference case library. FoamRSI first distills domain skills from cases within the same domain and then induces the shared software knowledge into a general skill, \textit{i.e.},
\begin{equation}
    s_k=\mathcal{A}_{I}(\mathcal{B}_k), \qquad
    s_g=\mathcal{A}_{I}(\{s_k\}_{k=1}^{K}),
    \label{eq:hierarchical_skill_induction}
\end{equation}
where $\mathcal{A}_{I}$ denotes the induction agent, $\mathcal{B}_k$ denotes the set of cases in the $k$-th domain cluster, $K$ is the number of domain clusters, and $s_k$ and $s_g$ indicate the corresponding domain skill and the general skill, respectively.
More specifically, the general skill specifies a shared workflow covering requirement interpretation, reference case selection, and configuration modification.
Domain skills provide scenario-specific configuration and verification rules, \textit{e.g.}, turbulence models and wall treatment for external aerodynamics, and recommend relevant reference cases from the library.
Such a hierarchical induction mechanism not only captures domain-specific knowledge for different physical scenarios, but also consolidates shared software knowledge into the general skill, thereby providing comprehensive and reusable guidance for CFD task resolution.
In the implementation, the general skill is included in the system prompt, while domain skills and reference cases are accessed on demand through provided directory paths.

To uncover the potential clusters of cases across physical scenarios, we adopt an unsupervised clustering strategy that adaptively determines the number of clusters and groups cases with similar physical characteristics.
Specifically, the clusters for various domains could be derived as follows,
\begin{equation}
    \{\mathcal{B}_k\}_{k=1}^{K}
    =\operatorname{Cluster}\!\left(
    \{\operatorname{Caption}(b)\}_{b\in\mathcal{B}}
    \right),
    \label{eq:case_clustering}
\end{equation}
where $\operatorname{Caption}(\cdot)$ generates the description of the physical scenario and simulation setup for case $b$, and $\operatorname{Cluster}(\cdot)$ groups similar cases into the same cluster and separates unrelated ones without predefining the number of clusters.
In the implementation, we adopt the LLM as the annotator to generate a descriptive caption for each case and then encode these captions into the latent space using Qwen3-Embedding-0.6B~\cite{zhang2025qwen3}.
After that, Louvain community detection~\cite{blondel2008fast} is adopted to partition the cases into semantically coherent clusters corresponding to various physical scenarios.

\subsection{Dual-level Recursive Evolution}
\label{sec:recursive_evolution}

Although hierarchical skill induction helps initialize essential software and domain knowledge, such a simple induction method cannot guarantee that the acquired knowledge is sufficient for achieving successful CFD task execution.
To address this limitation, we propose a dual-level recursive evolution mechanism that iteratively refines general and domain skills while synthesizing reusable tools for recurring or error-prone operations.

To be specific, the harness at iteration $t$ is derived as
\begin{equation}
    H_t=(\mathcal{S}_t,\mathcal{T}_t),
    \label{eq:evolving_harness}
\end{equation}
where $\mathcal{S}_t$ and $\mathcal{T}_t$ denote the sets of skill and tool at iteration $t$, respectively.
In the implementation, we initialize the skill set $\mathcal{S}_0$ with the general skill $s_g$ and domain skills $\{s_k\}_{k=1}^{K}$.
To facilitate compatibility with existing LLMs, we initialize $\mathcal{T}_0$ with the bash tools in the widely-used general harness, \textit{i.e.},  mini-SWE-agent~\cite{yang2024swe}, which supports basic and general-purpose shell operations.
During evolution, the initial tool in $\mathcal{T}_0$ remains fixed, while newly developed tools extend the tool set $\mathcal{T}_t$.
In the following, we elaborate on how skills and tools collaboratively evolve through RSI process.

\textbf{Resolution-aware Trajectory Reflection.}
To facilitate harness evolution, we acquire execution experience from trajectories generated during practical task execution and reflect on them to derive reusable knowledge and procedures~\cite{madaan2023self}.

Specifically, at each iteration $t$, we first generate trajectories for each task with LLMs,
\begin{equation}
    \tau_i^t=\mathcal{G}(x_i,H_t),
    \label{eq:multimodel_rollout}
\end{equation}
where $\tau_i^t$ denotes the trajectory for task $x_i$ at iteration $t$, and $\mathcal{G}(\cdot,\cdot)$ generates the execution trajectory of the selected LLM $\mathcal{L}$.
The corresponding outcome $y_i^t$ is obtained by evaluating the artifacts from the same execution using Eq.~\eqref{eq:success_outcome}.
After that, the reflection agent $\mathcal{A}_{R}$ first reviews individual trajectories and then separately consolidates the findings from successful and failed executions,
\begin{equation}
    \mathcal{R}_b^{(t)}
    =\mathcal{A}_{R}\!\left(
    \{\tau_i^t:y_i^t=b\}
    \right),\quad b\in\{0,1\},
    \label{eq:resolution_aware_reflection}
\end{equation}
where $\mathcal{R}_b^{(t)}$ denotes the recommendations derived from unresolved and successful executions.
Specifically, we adopt different reflection prompts~\cite{shinn2023reflexion} tailored to successful and failed trajectories, \textit{i.e.}, focusing on reusable procedures and potential improvements in successful execution, and missing knowledge and execution errors in failed ones.
Intuitively, reflecting on unresolved trajectories exposes knowledge gaps and erroneous operations, whereas reflecting on successful ones uncovers efficient procedures and avoidable interaction overhead.
Together, these complementary reflections distill actionable knowledge and procedures to guide harness evolution toward reliable task resolution.

\begin{algorithm}[t]
\caption{FoamRSI}
\label{alg:deal}
\normalsize
\begin{algorithmic}[1]
\Require Case library $\mathcal{B}$; evolution tasks $\{(x_i,o_i)\}$; initial tools $\mathcal{T}_0$; iterations $T$
\Statex \textbf{// Hierarchical Skill Induction}
\Statex \textit{// Case Clustering}
\State $\{\mathcal{B}_k\}_{k=1}^{K} \gets \operatorname{Cluster}(\{\operatorname{Caption}(b)\}_{b\in\mathcal{B}})$
\Statex \textit{// Skill Induction}
\State $s_k \gets \mathcal{A}_I(\mathcal{B}_k)$, $k=1,\ldots,K$
\State $s_g \gets \mathcal{A}_I(\{s_k\}_{k=1}^{K})$
\State $H_0 \gets (\{s_g\}\cup\{s_k\}_{k=1}^{K},\mathcal{T}_0)$

\Statex \textbf{// Dual-level Recursive Evolution}
\For{$t=0,\ldots,T-1$}
    \Statex \hspace{\algorithmicindent}\textit{// Trajectory Reflection}
    \For{each task $x_i$}
        \State $\tau_i^t \gets \mathcal{G}(x_i,H_t)$
        \State Obtain $y_i^t$ using Eq.~\eqref{eq:success_outcome}
    \EndFor
    \State $\mathcal{R}_b^{(t)} \gets \mathcal{A}_R(\{\tau_i^t:y_i^t=b\})$, $b\in\{0,1\}$
    \Statex \hspace{\algorithmicindent}\textit{// Skill and Tool Evolution}
    \State $\widetilde{\mathcal{S}}_t \gets \mathcal{A}_S(H_t,\{\mathcal{R}_b^{(t)}\}_{b\in\{0,1\}})$
    \State $\widetilde{\mathcal{T}}_t \gets \mathcal{A}_T(H_t,\{\mathcal{R}_b^{(t)}\}_{b\in\{0,1\}})$
    \Statex \hspace{\algorithmicindent}\textit{// Coordinated Consolidation}
    \State $(\mathcal{S}_{t+1},\mathcal{T}_{t+1}) \gets \mathcal{A}_C(\widetilde{\mathcal{S}}_t,\widetilde{\mathcal{T}}_t)$
    \State $H_{t+1} \gets (\mathcal{S}_{t+1},\mathcal{T}_{t+1})$
\EndFor
\State \Return $H_T$
\end{algorithmic}
\end{algorithm}

\textbf{Collaborative Harness Evolution.}
To exploit the distilled experience for harness refinement, we propose a collaborative evolution mechanism that simultaneously refines skills and agent tools to improve task resolution.

Specifically, at iteration $t$, the evolved skills and tools could be derived as follows,
\begin{equation}
    \begin{aligned}
        \widetilde{\mathcal{S}}_t
        &=\mathcal{A}_{S}\!\left(H_t,\{\mathcal{R}_b^{(t)}\}_{b\in\{0,1\}}\right),\\
        \widetilde{\mathcal{T}}_t
        &=\mathcal{A}_{T}\!\left(H_t,\{\mathcal{R}_b^{(t)}\}_{b\in\{0,1\}}\right),
    \end{aligned}
    \label{eq:collaborative_evolution}
\end{equation}
where $\mathcal{A}_{S}$ and $\mathcal{A}_{T}$ denote the skill and tool evolution agents, and $\widetilde{\mathcal{S}}_t$ and $\widetilde{\mathcal{T}}_t$ represent the corresponding revised skill and tool sets, respectively.
Such a mechanism improves the harness from two complementary perspectives.
On the one hand, $\mathcal{A}_{S}$ refines the general and domain skills to deliver more accurate domain knowledge and procedural guidance for CFD tasks.
On the other hand, $\mathcal{A}_{T}$ consolidates recurring or error-prone operation sequences into reusable tools~\cite{qian2023creator,cai2024large,yuan2024craft}, thereby reducing interaction overhead and mitigating execution errors.

\begin{table*}[t]
\centering
\caption{Comparisons with state-of-the-art harnesses on the FoamBench benchmark. We report success rates (\%) in Eq.~\ref{eq:success_outcome} and Avg. is computed over all evaluated LLMs.}
\label{tab:foambench}
\tablestyle{5pt}{1.6}
\begin{tabular}{lcccccc}
\toprule
\multirow{2}{*}{Harness}
& \multicolumn{6}{c}{Success Rate (\%)} \\
& \modelicon{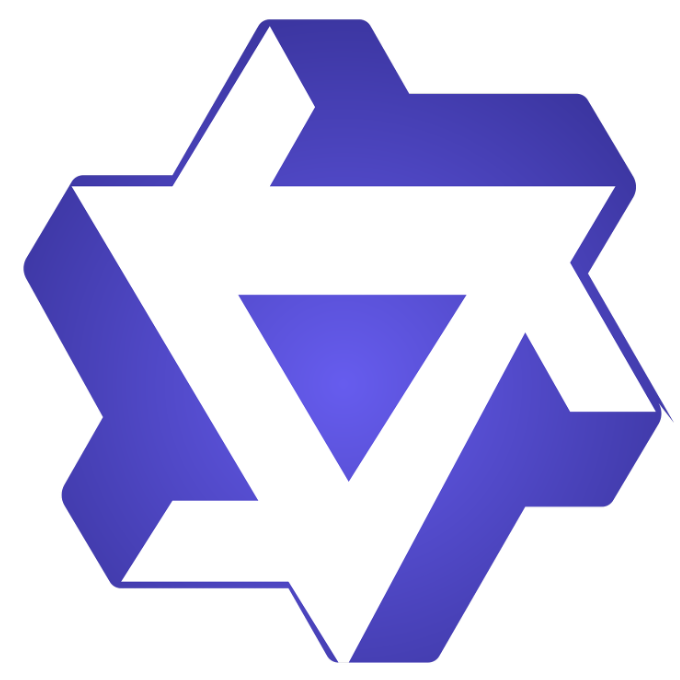}Qwen3.8-Max
& \modelicon{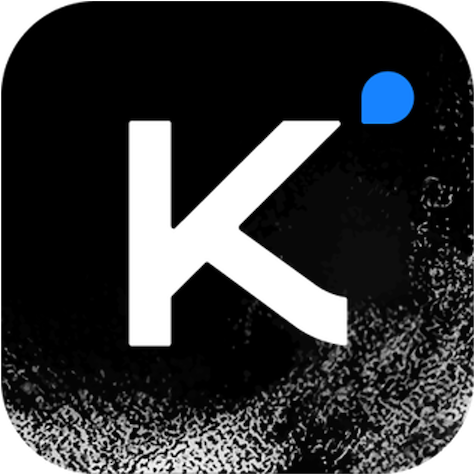}Kimi-K3
& \modelicon{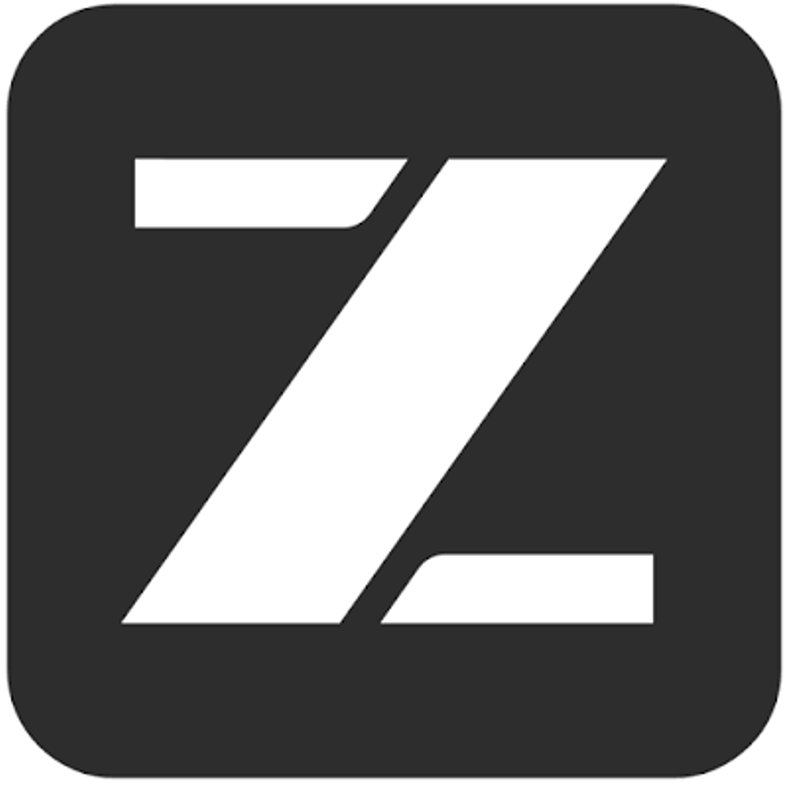}GLM-5.3
& \modelicon{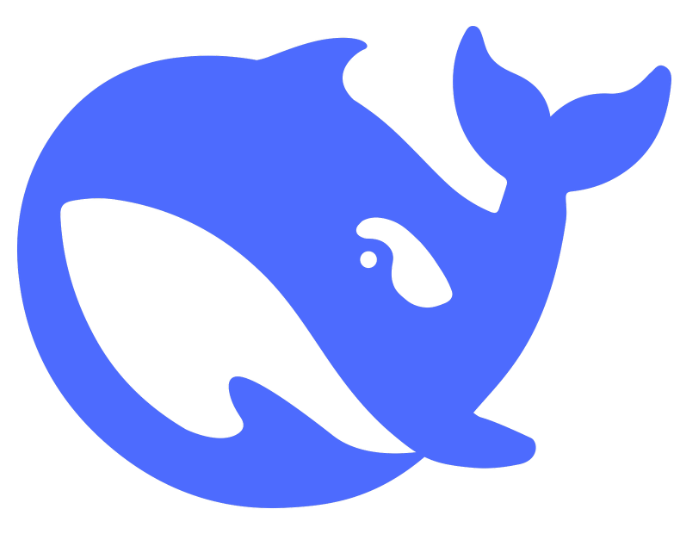}DS-V4.1-Flash
& \modelicon{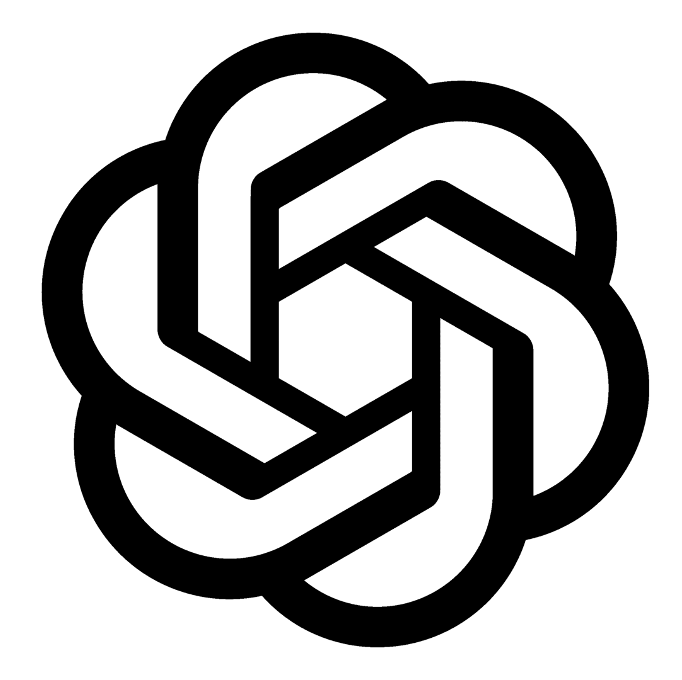}GPT-6 Sol
& Avg. \\
\midrule

\multicolumn{7}{c}{\textit{\textbf{General Harness}}} \\
\midrule

Claude Code
& 53.6 & 53.6 & 60.0 & 66.4 & 68.2 & 60.4 \\

Codex
& 51.8 & 54.5 & 63.6 & 68.2 & 70.9 & 61.8 \\

mini-SWE-agent
& 55.5 & 53.6 & 61.8 & 66.4 & 70.0 & 61.5 \\

\midrule
\multicolumn{7}{c}{\textit{\textbf{CFD-Oriented Harness}}} \\
\midrule

MetaOpenFOAM
& 6.4 & 27.3 & 18.2 & 24.5 & 27.3 & 20.7 \\

Foam-Agent
& 42.7 & 45.5 & 42.7 & 45.5 & 48.2 & 44.9 \\

\rowcolor{pink!30}
FoamRSI (Ours)
& 80.0 & 73.6 & 75.5 & 84.5 & 85.5 & 79.8 \\

\bottomrule
\end{tabular}
\end{table*}

\textbf{Coordinated Consolidation.}
Although skills and tools evolve from the same harness, the separate updates might introduce inconsistency between them, \textit{e.g.}, the evolved tool might be incompatible with the existing skill.

To remedy this, we employ a coordination agent to align the revised skills and tools, \textit{i.e.},
\begin{equation}
    \begin{gathered}
        \left(\mathcal{S}_{t+1},\mathcal{T}_{t+1}\right)
        =\mathcal{A}_{C}\!\left(
        \widetilde{\mathcal{S}}_t,\widetilde{\mathcal{T}}_t
        \right),\\
        H_{t+1}
        =\left(\mathcal{S}_{t+1},\mathcal{T}_{t+1}\right).
    \end{gathered}
    \label{eq:coordinated_consolidation}
\end{equation}
where $\mathcal{A}_{C}$ denotes the coordination agent. Specifically, the coordination agent would update the skills to accommodate the evolved tools, \textit{i.e.}, encouraging the correct invocation of the evolved tools through aligning skill instructions with tool capabilities. For example, after introducing a tool for inspecting related configuration entries, the coordination agent updates the general skill to require this inspection before parameter modification, helping LLMs identify settings that need to be updated together.

After consolidation, the updated harness $H_{t+1}$ is employed to generate new trajectories, which support the next round of resolution-aware trajectory reflection and collaborative harness evolution.
By repeating these steps, FoamRSI progressively refines the harness through practical execution feedback.
The overall procedure is summarized in Algorithm~\ref{alg:deal}.

\section{Experiments}
\label{sec:experiments}

In this section, we conduct extensive experiments to evaluate the effectiveness of FoamRSI, followed by ablation studies and analytic experiments on its key designs.

\subsection{Experiment Configurations}
\textbf{Benchmark.}
To comprehensively evaluate the effectiveness of FoamRSI, we conduct experiments on FoamBench~\cite{somasekharan2025cfdllmbench}, a widely-used benchmark for evaluating LLMs in automated CFD scenarios.
Specifically, FoamBench comprises 110 simulation tasks across diverse physical scenarios, such as thermal convection, combustion, multiphase flow, and supersonic flow, requiring agents to configure and execute end-to-end OpenFOAM workflows from task specifications.
To support harness evolution, six CFD domain experts constructed a training set of 36 tasks based on the 248-case reference library, covering domain setup, physics specification, and solver configuration.
After that, the training set is used exclusively for harness evolution, while all tasks in FoamBench are reserved for evaluation.

\textbf{Implementation Details.}
For comprehensive evaluation, we evaluate our proposed FoamRSI using five representative LLMs, \textit{i.e.}, Qwen3.8-Max~\cite{qwen38}, Kimi-K3~\cite{team2026kimi}, GLM-5.3~\cite{zeng2026glm}, DeepSeek-V4.1-Flash (abbreviated as DS-V4.1-Flash)~\cite{xu2026deepseek}, and GPT-6 Sol~\cite{openai2026gpt6sol}.
During the evolution process, we initialize $\mathcal{T}_0$ with mini-SWE-agent~\cite{yang2024swe} and employ Qwen3.8-Max, GLM-5.3, and DeepSeek-V4.1-Flash to generate trajectories in Eq.~\eqref{eq:multimodel_rollout}, while treating DeepSeek-V4.1-Flash within Claude Code as the reflection, evolution, and coordination agents.
In the implementation, we perform four iterations of harness evolution for evolution experiments and set the sampling temperature to $0.6$ for all evaluation experiments.
We report experimental results averaged over three runs.

\subsection{Comparisons with State-of-the-Art Methods}
We compare our method with the widely-used general harnesses, \textit{i.e.}, Claude Code, Codex, and mini-SWE-agent, as well as CFD-oriented harnesses, \textit{i.e.}, MetaOpenFOAM~\cite{chen2024metaopenfoam} and Foam-Agent~\cite{yue2026foam}.
Specifically, following Foam-Agent, we adopt its reference case library comprising 248 cases for hierarchical skill induction.
In the implementation, we provide general-purpose harnesses with the path to the reference case library, allowing them to independently consult relevant cases for task execution.
As for CFD-oriented harnesses, we follow the default configurations described in the corresponding papers, while using Qwen3-Embedding-0.6B as the embedding model for retrieving relevant cases.

From the results in Table~\ref{tab:foambench}, one could have the following observations and conclusions:
i) general-purpose harnesses generally outperform existing CFD-oriented harnesses in success rate,
suggesting that manually designed workflows and tools often misalign with the native capabilities and interaction patterns of modern LLMs;
ii) the proposed FoamRSI consistently outperforms both general-purpose and CFD-oriented baselines in success rate, demonstrating the effectiveness of developing CFD-oriented harnesses through recursive self-improvement;
iii) FoamRSI substantially improves task resolution across various state-of-the-art LLMs, suggesting that the evolved knowledge and tools could generalize across different models.

\begin{table}[t]
\centering
\caption{Ablation studies on the components of FoamRSI, where ``Initial'' denotes hierarchical skill induction, ``Skill'' denotes skill evolution, and ``Tool'' denotes tool evolution.}
\label{tab:skill_agent_ablation}
\tablestyle{3pt}{1.6}
\begin{tabular}{ccccc}
\toprule
Initial
& Skill
& Tool
& \shortstack{Success Rate}
& \shortstack{Token Usage} \\
\midrule

$\times$ & $\times$ & $\times$ & 55.5 & 1.5 \\

$\checkmark$ & $\times$ & $\times$ & 64.5 & 1.1 \\

$\checkmark$ & $\checkmark$ & $\times$ & 76.4 & 0.9 \\

$\checkmark$ & $\times$ & $\checkmark$ & 68.2 & 0.9 \\

$\checkmark$ & $\checkmark$ & $\checkmark$ & 80.0 & 0.7 \\

\bottomrule
\end{tabular}
\end{table}

\begin{table}[t]
\centering
\caption{Analytic studies on hierarchical skill designs, where ``w/o'' denotes without.}
\label{tab:hierarchical_skill_ablation}
\tablestyle{6pt}{1.6}
\begin{tabular}{lcc}
\toprule
Variants & Success Rate & Token Usage \\
\midrule

Vanilla & 55.5 & 1.5 \\

w/o Domain Skills & 69.1 & 1.0 \\

w/o General Skill & 70.0 & 1.1 \\

Default & 80.0 & 0.7 \\

\bottomrule
\end{tabular}
\end{table}

\begin{table}[t]
\centering
\caption{Ablation studies on trajectory reflection, where ``Joint'' denotes summarizing all trajectories together without distinguishing between successful and failed outcomes.
}
\label{tab:reflection_ablation}
\tablestyle{6pt}{1.6}
\begin{tabular}{lcc}
\toprule
Variants & Success Rate & Token Usage \\
\midrule

w/o Failure & 65.5 & 0.9 \\

w/o Success & 70.0 & 1.1 \\

Joint & 73.6 & 0.9 \\

Default & 80.0 & 0.7 \\

\bottomrule
\end{tabular}
\end{table}

\begin{figure}[t]
    \centering
    \includegraphics[width=0.95\linewidth]{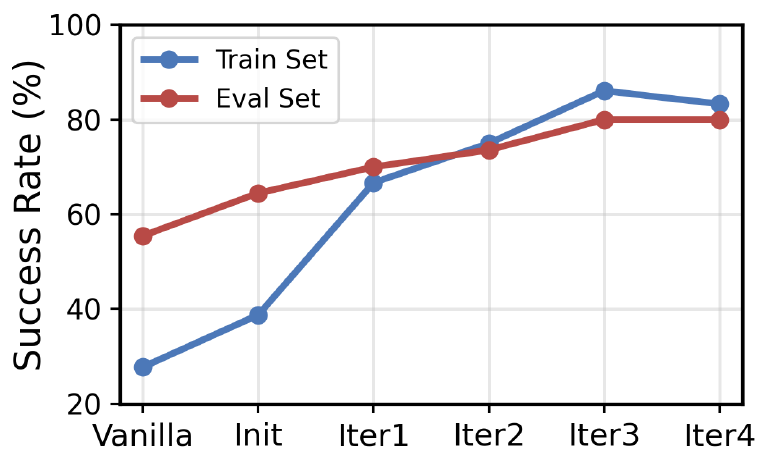}
    \caption{Success rates across harness evolution stages.}
    \label{fig:evolution}
\end{figure}

\subsection{Ablation and Analytic Studies}
In this section, we conduct ablation studies and analytic experiments to investigate the effectiveness of FoamRSI.
Unless otherwise specified, we use Qwen3.8-Max for ablation studies and report token usage in millions (M).

\begin{figure*}[t]
    \centering
    \includegraphics[width=\linewidth]{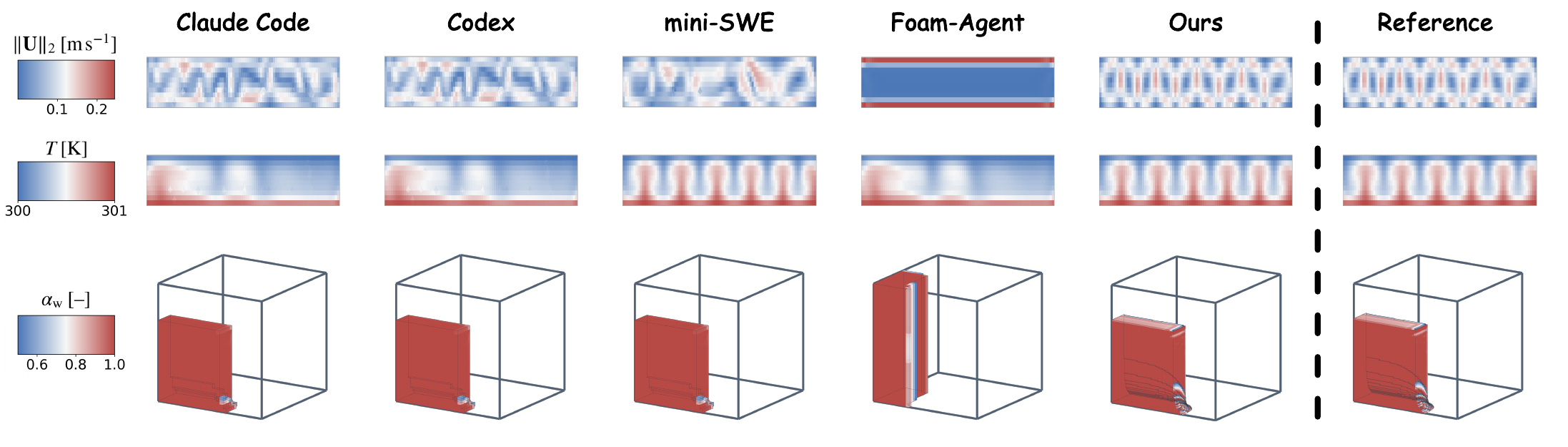}
    \caption{Visualization of simulation results produced by different harnesses. From top to bottom, we present velocity magnitude, temperature, and water volume fraction, with the corresponding reference results shown in the last column.}
    \label{fig:simulation_visualization}
\end{figure*}

\begin{table*}[t]
\centering
\caption{Analytic study on skill and tool evolution in FoamRSI.
$+$, $-$, and $\Delta$ denote additions, deletions, and modifications
within each iteration, respectively. We report success rates (\%) on the training and evaluation sets.}
\label{tab:skill_tool_evolution}
\tablestyle{12pt}{1.6}
\begin{tabular}{lcccccc}
\toprule
\multirow{2}{*}{Stage}
& \multicolumn{2}{c}{Evolution ($+ / - / \Delta$)}
& \multicolumn{2}{c}{Total Count}
& \multicolumn{2}{c}{Success Rate (\%)} \\
& Skill & Agent Tools
& Skills & Tools
& Train & Eval \\
\midrule

Vanilla
& -- & -- & -- & -- & 27.8 & 55.5 \\

\midrule

Initial
& 12 / 0 / 0 & -- & 12 & 0 & 38.8 & 64.5 \\

Iteration 1
& 1 / 0 / 6 & 3 / 0 / 0 & 13 & 3 & 66.7 & 70.0 \\

Iteration 2
& 0 / 0 / 4 & 1 / 0 / 2 & 13 & 4 & 75.0 & 73.6 \\

Iteration 3
& 0 / 0 / 3 & 2 / 0 / 1 & 13 & 6 & 86.1 & 80.0 \\

Iteration 4
& 0 / 0 / 3 & 0 / 0 / 3 & 13 & 6 & 83.3 & 80.0 \\

\bottomrule
\end{tabular}
\end{table*}

\textbf{Ablation Studies on Evolution Components.}
To verify the effectiveness of each component, we investigate the variants of FoamRSI in Table~\ref{tab:skill_agent_ablation}, from which one could have the following conclusions:
i) hierarchical skill initialization improves task success over the vanilla harness, suggesting that knowledge acquired from reference cases provides valuable guidance for CFD tasks;
ii) both skill evolution and tool evolution contribute to performance improvements, while combining them achieves the best performance, highlighting their complementary roles in harness refinement;
iii) simultaneously evolving skills and tools not only improves the success rate, but also facilitates reducing token usage.

\textbf{Ablation Studies on Hierarchical Skill Designs.}
To investigate the effects of domain and software knowledge, we conduct analytic experiments by removing either the domain skills or the general skill from the final harness, respectively.
As shown in Table~\ref{tab:hierarchical_skill_ablation}, removing either type of skill would degrade task success, while retaining both achieves the best performance.
Such results suggest that domain-specific guidance and shared software knowledge complement each other in resolving CFD tasks, supporting the hierarchical design of skill induction.

\textbf{Ablation Studies on Trajectory Reflection.}
We compare different reflection strategies in Table~\ref{tab:reflection_ablation} to verify the effectiveness of resolution-aware reflection.
From the results, excluding either failed or successful trajectories would degrade performance, suggesting that both types of trajectories provide useful experience for harness evolution.
Besides, separately reflecting on successful and failed trajectories outperforms summarizing them together, highlighting the benefit of distinguishing execution outcomes during reflection.

\textbf{Visualization of Simulation Results.}
We visualize the simulation results of different harnesses in Fig.~\ref{fig:simulation_visualization}, including velocity magnitude, temperature, and water volume fraction.
Compared with existing harnesses, FoamRSI generates physical fields that align more closely with the reference solutions, suggesting that the evolved harness more accurately configures and executes end-to-end OpenFOAM workflows for CFD tasks.

\textbf{Analytic Study on Harness Evolution.}
To investigate how FoamRSI progressively refines the harness, we carry out an analytic study tracking task resolution across evolution stages.
As demonstrated in Fig.~\ref{fig:evolution}, hierarchical skill induction boosts initial performance on both the training and evaluation sets.
Subsequently, skill and tool co-evolution yields steady performance gains across iterations, demonstrating that FoamRSI continuously distills useful knowledge and tools through execution feedback.
Besides, these performance gains gradually diminish in later iterations, indicating that extractable knowledge and insights from execution feedback eventually saturate.

\textbf{Analytic Study on Skill and Tool Evolution.}
To investigate how skills and tools evolve during RSI, we report their additions, deletions, and modifications across iterations in Table~\ref{tab:skill_tool_evolution}.
From the results, one could have the following observations and conclusions:
i) during early iterations, FoamRSI introduces new tools and continuously revises existing skills, accompanied by substantial gains in task resolution;
ii) in the later stages of evolution, FoamRSI shifts toward refining existing skills and tools without introducing new ones, while evaluation performance stabilizes.
Such results suggest that FoamRSI not only expands the functional capabilities of the harness, but also consolidates and refines the distilled knowledge and tools through iterative execution feedback.
\section{Conclusion}
\label{sec:conclusion}

In this paper, we study a novel and practical problem in CFD scenarios, \textit{i.e.}, developing CFD-oriented harnesses through the recursive self-improvement (RSI) paradigm.
To this end, we propose FoamRSI, a framework that progressively refines domain and software skills and develops reusable tools through dual-level harness co-evolution.
Specifically, we introduce hierarchical skill induction to distill domain-specific priors from reference cases and abstract shared software knowledge, providing complementary guidance for CFD tasks.
Building on this foundation, we design dual-level recursive evolution to co-evolve skills and agent tools through iterative reflection and consolidation.
Experiments on the CFD-oriented benchmark demonstrate that FoamRSI improves task success across various LLMs, and ablation studies verify the effectiveness of the key designs.
In the future, we will explore the potential of FoamRSI in more industrial software scenarios, such as structural analysis and circuit simulation.

{
    \small
    \bibliographystyle{ieeenat_fullname}
    \bibliography{main}

\begin{thebibliography}{56}
\providecommand{\natexlab}[1]{#1}
\providecommand{\url}[1]{\texttt{#1}}
\expandafter\ifx\csname urlstyle\endcsname\relax
  \providecommand{\doi}[1]{doi: #1}\else
  \providecommand{\doi}{doi: \begingroup \urlstyle{rm}\Url}\fi

\bibitem[Agrawal et~al.(2026)Agrawal, Tan, Soylu, Ziems, Khare, Opsahl-Ong, Singhvi, Shandilya, Ryan, Jiang, et~al.]{agrawal2026gepa}
Lakshya~A Agrawal, Shangyin Tan, Dilara Soylu, Noah Ziems, Rishi Khare, Krista Opsahl-Ong, Arnav Singhvi, Herumb Shandilya, Michael~J Ryan, Meng Jiang, et~al.
\newblock Gepa: Reflective prompt evolution can outperform reinforcement learning.
\newblock In \emph{ICLR}, 2026.

\bibitem[{Anthropic}(2025)]{anthropic2025claudecode}
{Anthropic}.
\newblock {Claude Code}.
\newblock \url{https://www.anthropic.com/product/claude-code}, 2025.

\bibitem[Blazek(2015)]{blazek2015computational}
Jiri Blazek.
\newblock \emph{Computational fluid dynamics: principles and applications}.
\newblock Elsevier, 2015.

\bibitem[Blondel et~al.(2008)Blondel, Guillaume, Lambiotte, and Lefebvre]{blondel2008fast}
Vincent~D Blondel, Jean-Loup Guillaume, Renaud Lambiotte, and Etienne Lefebvre.
\newblock Fast unfolding of communities in large networks.
\newblock \emph{Journal of statistical mechanics: theory and experiment}, 2008.

\bibitem[Cai et~al.(2024)Cai, Wang, Ma, Chen, and Zhou]{cai2024large}
Tianle Cai, Xuezhi Wang, Tengyu Ma, Xinyun Chen, and Denny Zhou.
\newblock Large language models as tool makers.
\newblock In \emph{ICLR}, 2024.

\bibitem[Chen et~al.(2024)Chen, Zhu, Zhou, and Ren]{chen2024metaopenfoam}
Yuxuan Chen, Xu Zhu, Hua Zhou, and Zhuyin Ren.
\newblock Metaopenfoam: an llm-based multi-agent framework for cfd.
\newblock \emph{arXiv preprint arXiv:2407.21320}, 2024.

\bibitem[Dong et~al.(2025)Dong, Lu, and Yang]{dong2025fine}
Zhehao Dong, Zhen Lu, and Yue Yang.
\newblock Fine-tuning a large language model for automating computational fluid dynamics simulations.
\newblock \emph{Theoretical and Applied Mechanics Letters}, 2025.

\bibitem[Fan et~al.(2026)Fan, Hu, Wu, Ge, Miao, Zhang, Sun, Wang, and Zhang]{fan2026chatcfd}
E Fan, Kang Hu, Zhuowen Wu, Jiangyang Ge, Jiawei Miao, Yuzhi Zhang, He Sun, Weizong Wang, and Tianhan Zhang.
\newblock Chatcfd: A large language model-driven agent for end-to-end computational fluid dynamics automation with structured knowledge and reasoning.
\newblock \emph{Advanced Intelligent Discovery}, 2026.

\bibitem[Feng et~al.(2026)Feng, Xu, and Chu]{feng2026openfoamgpt}
Jingsen Feng, Ran Xu, and Xu Chu.
\newblock Openfoamgpt 2.0: End-to-end, trustworthy automation for computational fluid dynamics.
\newblock \emph{International Journal of Heat and Fluid Flow}, 2026.

\bibitem[Fernando et~al.(2023)Fernando, Banarse, Michalewski, Osindero, and Rockt{\"a}schel]{fernando2023promptbreeder}
Chrisantha Fernando, Dylan Banarse, Henryk Michalewski, Simon Osindero, and Tim Rockt{\"a}schel.
\newblock Promptbreeder: Self-referential self-improvement via prompt evolution.
\newblock \emph{arXiv preprint arXiv:2309.16797}, 2023.

\bibitem[Fu et~al.(2024)Fu, Kim, Kim, Sohn, Logeswaran, Bae, and Lee]{fu2024autoguide}
Yao Fu, Dong-Ki Kim, Jaekyeom Kim, Sungryull Sohn, Lajanugen Logeswaran, Kyunghoon Bae, and Honglak Lee.
\newblock Autoguide: Automated generation and selection of context-aware guidelines for large language model agents.
\newblock In \emph{NeurIPS}, 2024.

\bibitem[Giampieri et~al.(2020)Giampieri, Ling-Chin, Ma, Smallbone, and Roskilly]{automotive_manufacturing}
A Giampieri, J Ling-Chin, Z Ma, A Smallbone, and AP Roskilly.
\newblock A review of the current automotive manufacturing practice from an energy perspective.
\newblock \emph{Applied Energy}, 2020.

\bibitem[Honovich et~al.(2023)Honovich, Shaham, Bowman, and Levy]{honovich2023instruction}
Or Honovich, Uri Shaham, Samuel~R Bowman, and Omer Levy.
\newblock Instruction induction: From few examples to natural language task descriptions.
\newblock In \emph{ACL}, 2023.

\bibitem[Hu et~al.(2025)Hu, Lu, and Clune]{hu2025automated}
Shengran Hu, Cong Lu, and Jeff Clune.
\newblock Automated design of agentic systems.
\newblock In \emph{ICLR}, 2025.

\bibitem[Iranzo(2019)]{iranzo2019cfd}
Alfredo Iranzo.
\newblock Cfd applications in energy engineering research and simulation: An introduction to published reviews.
\newblock \emph{Processes}, 2019.

\bibitem[Jimenez et~al.(2024)Jimenez, Yang, Wettig, Yao, Pei, Press, and Narasimhan]{jimenez2024swe}
Carlos~E Jimenez, John Yang, Alexander Wettig, Shunyu Yao, Kexin Pei, Ofir Press, and Karthik Narasimhan.
\newblock Swe-bench: Can language models resolve real-world github issues?
\newblock In \emph{ICLR}, 2024.

\bibitem[Karpukhin et~al.(2020)Karpukhin, Oguz, Min, Lewis, Wu, Edunov, Chen, and Yih]{karpukhin2020dense}
Vladimir Karpukhin, Barlas Oguz, Sewon Min, Patrick Lewis, Ledell Wu, Sergey Edunov, Danqi Chen, and Wen-tau Yih.
\newblock Dense passage retrieval for open-domain question answering.
\newblock In \emph{EMNLP}, 2020.

\bibitem[Khattab et~al.(2024)Khattab, Singhvi, Maheshwari, Zhang, Santhanam, Haq, Sharma, Joshi, Moazam, Miller, et~al.]{khattab2024dspy}
Omar Khattab, Arnav Singhvi, Paridhi Maheshwari, Zhiyuan Zhang, Keshav Santhanam, Saiful Haq, Ashutosh Sharma, Thomas Joshi, Hanna Moazam, Heather Miller, et~al.
\newblock Dspy: Compiling declarative language model calls into state-of-the-art pipelines.
\newblock In \emph{ICLR}, 2024.

\bibitem[Lewis et~al.(2020)Lewis, Perez, Piktus, Petroni, Karpukhin, Goyal, K{\"u}ttler, Lewis, Yih, Rockt{\"a}schel, et~al.]{lewis2020retrieval}
Patrick Lewis, Ethan Perez, Aleksandra Piktus, Fabio Petroni, Vladimir Karpukhin, Naman Goyal, Heinrich K{\"u}ttler, Mike Lewis, Wen-tau Yih, Tim Rockt{\"a}schel, et~al.
\newblock Retrieval-augmented generation for knowledge-intensive nlp tasks.
\newblock In \emph{NeurIPS}, 2020.

\bibitem[Liu et~al.(2024)Liu, Yu, Zhang, Xu, Lei, Lai, Gu, Ding, Men, Yang, et~al.]{liu2024agentbench}
Xiao Liu, Hao Yu, Hanchen Zhang, Yifan Xu, Xuanyu Lei, Hanyu Lai, Yu Gu, Hangliang Ding, Kaiwen Men, Kejuan Yang, et~al.
\newblock Agentbench: Evaluating llms as agents.
\newblock In \emph{ICLR}, 2024.

\bibitem[Madaan et~al.(2023)Madaan, Tandon, Gupta, Hallinan, Gao, Wiegreffe, Alon, Dziri, Prabhumoye, Yang, et~al.]{madaan2023self}
Aman Madaan, Niket Tandon, Prakhar Gupta, Skyler Hallinan, Luyu Gao, Sarah Wiegreffe, Uri Alon, Nouha Dziri, Shrimai Prabhumoye, Yiming Yang, et~al.
\newblock Self-refine: Iterative refinement with self-feedback.
\newblock In \emph{NeurIPS}, 2023.

\bibitem[Mani and Dorgan(2023)]{mani2023perspective}
Mori Mani and Andrew~J Dorgan.
\newblock A perspective on the state of aerospace computational fluid dynamics technology.
\newblock \emph{Annual Review of Fluid Mechanics}, 2023.

\bibitem[{OpenAI}(2025)]{openai2025codex}
{OpenAI}.
\newblock {Introducing Codex}.
\newblock \url{https://openai.com/index/introducing-codex/}, 2025.

\bibitem[{OpenAI}(2026)]{openai2026gpt6sol}
{OpenAI}.
\newblock {GPT-6 Astra System Card}.
\newblock \url{https://deploymentsafety.openai.com/gpt-6-astra/sec:appendix-sol-luna}, 2026.
\newblock Appendix: GPT-6 Sol and GPT-6 Luna, September 22, 2026.

\bibitem[Pandey et~al.(2025)Pandey, Xu, Wang, and Chu]{pandey2501openfoamgpt}
Sandeep Pandey, Ran Xu, Wenkang Wang, and Xu Chu.
\newblock Openfoamgpt: a rag-augmented llm agent for openfoam-based computational fluid dynamics.
\newblock \emph{arXiv preprint arXiv:2501.06327}, 2025.

\bibitem[Patil et~al.(2024)Patil, Zhang, Wang, and Gonzalez]{patil2024gorilla}
Shishir~G Patil, Tianjun Zhang, Xin Wang, and Joseph~E Gonzalez.
\newblock Gorilla: Large language model connected with massive apis.
\newblock In \emph{NeurIPS}, 2024.

\bibitem[Qian et~al.(2023)Qian, Han, Fung, Qin, Liu, and Ji]{qian2023creator}
Cheng Qian, Chi Han, Yi Fung, Yujia Qin, Zhiyuan Liu, and Heng Ji.
\newblock Creator: Tool creation for disentangling abstract and concrete reasoning of large language models.
\newblock In \emph{EMNLP}, 2023.

\bibitem[Qin et~al.(2024)Qin, Liang, Ye, Zhu, Yan, Lu, Lin, Cong, Tang, Qian, et~al.]{qin2024toolllm}
Yujia Qin, Shihao Liang, Yining Ye, Kunlun Zhu, Lan Yan, Yaxi Lu, Yankai Lin, Xin Cong, Xiangru Tang, Bill Qian, et~al.
\newblock Toolllm: Facilitating large language models to master 16000+ real-world apis.
\newblock In \emph{ICLR}, 2024.

\bibitem[{Qwen Team}(2026)]{qwen38}
{Qwen Team}.
\newblock Qwen3.8-max: A new bar for coding and cowork.
\newblock \url{https://qwen.ai/blog?id=qwen3.8}, 2026.

\bibitem[Schick et~al.(2023)Schick, Dwivedi-Yu, Dess{\`\i}, Raileanu, Lomeli, Hambro, Zettlemoyer, Cancedda, and Scialom]{schick2023toolformer}
Timo Schick, Jane Dwivedi-Yu, Roberto Dess{\`\i}, Roberta Raileanu, Maria Lomeli, Eric Hambro, Luke Zettlemoyer, Nicola Cancedda, and Thomas Scialom.
\newblock Toolformer: Language models can teach themselves to use tools.
\newblock In \emph{NeurIPS}, 2023.

\bibitem[Shinn et~al.(2023)Shinn, Cassano, Gopinath, Narasimhan, and Yao]{shinn2023reflexion}
Noah Shinn, Federico Cassano, Ashwin Gopinath, Karthik Narasimhan, and Shunyu Yao.
\newblock Reflexion: Language agents with verbal reinforcement learning.
\newblock In \emph{NeurIPS}, 2023.

\bibitem[Somasekharan et~al.(2025)Somasekharan, Yue, Cao, Li, Emami, Bhargav, Acharya, Xie, and Pan]{somasekharan2025cfdllmbench}
Nithin Somasekharan, Ling Yue, Yadi Cao, Weichao Li, Patrick Emami, Pochinapeddi~Sai Bhargav, Anurag Acharya, Xingyu Xie, and Shaowu Pan.
\newblock Cfdllmbench: A benchmark suite for evaluating large language models in computational fluid dynamics.
\newblock \emph{arXiv preprint arXiv:2509.20374}, 2025.

\bibitem[Suzgun et~al.(2026)Suzgun, Yuksekgonul, Bianchi, Jurafsky, and Zou]{suzgun2026dynamic}
Mirac Suzgun, Mert Yuksekgonul, Federico Bianchi, Dan Jurafsky, and James Zou.
\newblock Dynamic cheatsheet: Test-time learning with adaptive memory.
\newblock In \emph{ACL}, 2026.

\bibitem[Team et~al.(2026)Team, Bai, Bai, Bao, Cai, Cai, Cao, Cao, Chai, Charles, et~al.]{team2026kimi}
Kimi Team, Tongtong Bai, Yifan Bai, Yiping Bao, Jianfeng Cai, Xinyuan Cai, Peizhou Cao, Yuxuan Cao, Ziwei Chai, Y Charles, et~al.
\newblock Kimi k3: Open frontier intelligence.
\newblock \emph{arXiv preprint arXiv:2607.24653}, 2026.

\bibitem[Von~Luxburg(2007)]{von2007tutorial}
Ulrike Von~Luxburg.
\newblock A tutorial on spectral clustering.
\newblock \emph{Statistics and computing}, 2007.

\bibitem[Wang et~al.(2023)Wang, Xie, Jiang, Mandlekar, Xiao, Zhu, Fan, and Anandkumar]{wang2023voyager}
Guanzhi Wang, Yuqi Xie, Yunfan Jiang, Ajay Mandlekar, Chaowei Xiao, Yuke Zhu, Linxi Fan, and Anima Anandkumar.
\newblock Voyager: An open-ended embodied agent with large language models.
\newblock \emph{arXiv preprint arXiv:2305.16291}, 2023.

\bibitem[Wang et~al.(2025{\natexlab{a}})Wang, Xu, Feng, Zhang, Pandey, and Chu]{wang2025status}
Wenkang Wang, Ran Xu, Jingsen Feng, Qingfu Zhang, Sandeep Pandey, and Xu Chu.
\newblock A status quo investigation of large-language models for cost-effective computational fluid dynamics automation with openfoamgpt.
\newblock \emph{Theoretical and Applied Mechanics Letters}, 2025{\natexlab{a}}.

\bibitem[Wang et~al.(2024)Wang, Chen, Yuan, Zhang, Li, Peng, and Ji]{wang2024executable}
Xingyao Wang, Yangyi Chen, Lifan Yuan, Yizhe Zhang, Yunzhu Li, Hao Peng, and Heng Ji.
\newblock Executable code actions elicit better llm agents.
\newblock \emph{arXiv preprint arXiv:2402.01030}, 2024.

\bibitem[Wang et~al.(2025{\natexlab{b}})Wang, Li, Song, Xu, Tang, Zhuge, Pan, Song, Li, Singh, et~al.]{wang2025openhands}
Xingyao Wang, Boxuan Li, Yufan Song, Frank~F Xu, Xiangru Tang, Mingchen Zhuge, Jiayi Pan, Yueqi Song, Bowen Li, Jaskirat Singh, et~al.
\newblock Openhands: An open platform for ai software developers as generalist agents.
\newblock In \emph{ICLR}, 2025{\natexlab{b}}.

\bibitem[Weller et~al.(1998)Weller, Tabor, Jasak, and Fureby]{weller1998tensorial}
Henry~G Weller, Gavin Tabor, Hrvoje Jasak, and Christer Fureby.
\newblock A tensorial approach to computational continuum mechanics using object-oriented techniques.
\newblock \emph{Computers in physics}, 12\penalty0 (6):\penalty0 620--631, 1998.

\bibitem[Xia et~al.(2025)Xia, Deng, Dunn, and Zhang]{xia2025demystifying}
Chunqiu~Steven Xia, Yinlin Deng, Soren Dunn, and Lingming Zhang.
\newblock Demystifying llm-based software engineering agents.
\newblock \emph{Proceedings of the ACM on Software Engineering}, 2025.

\bibitem[Xia et~al.(2026)Xia, Chen, Wang, Liu, Zeng, Wang, Han, Zhou, Zhao, Chen, et~al.]{xia2026skillrl}
Peng Xia, Jianwen Chen, Hanyang Wang, Jiaqi Liu, Kaide Zeng, Yu Wang, Siwei Han, Yiyang Zhou, Xujiang Zhao, Haifeng Chen, et~al.
\newblock Skillrl: Evolving agents via recursive skill-augmented reinforcement learning.
\newblock \emph{arXiv preprint arXiv:2602.08234}, 2026.

\bibitem[Xu et~al.(2026)Xu, Li, Lin, Xue, Xian, Xu, Wu, Zhang, Deng, Yu, et~al.]{xu2026deepseek}
Anyi Xu, B Li, Bangcai Lin, Bing Xue, BingCheng Xian, Bingzheng Xu, Bochao Wu, Bowei Zhang, Boyi Deng, CC Yu, et~al.
\newblock Deepseek-v4. 1-flash: Pushing the limits of kv cache compression.
\newblock \emph{arXiv preprint arXiv:2609.19969}, 2026.

\bibitem[Xu et~al.(2025)Xu, Wang, Wang, Chen, Luo, Yao, Wang, and He]{xu2025cfdagent}
Zhaoyue Xu, Long Wang, Chunyu Wang, Yixin Chen, Qingyong Luo, Hua-Dong Yao, Shizhao Wang, and Guowei He.
\newblock Cfdagent: A language-guided, zero-shot multi-agent system for complex flow simulation.
\newblock \emph{Physics of Fluids}, 2025.

\bibitem[Yang et~al.(2024)Yang, Jimenez, Wettig, Lieret, Yao, Narasimhan, and Press]{yang2024swe}
John Yang, Carlos Jimenez, Alexander Wettig, Kilian Lieret, Shunyu Yao, Karthik Narasimhan, and Ofir Press.
\newblock Swe-agent: Agent-computer interfaces enable automated software engineering.
\newblock In \emph{NeurIPS}, 2024.

\bibitem[Yao et~al.(2022)Yao, Zhao, Yu, Du, Shafran, Narasimhan, and Cao]{yao2022react}
Shunyu Yao, Jeffrey Zhao, Dian Yu, Nan Du, Izhak Shafran, Karthik Narasimhan, and Yuan Cao.
\newblock React: Synergizing reasoning and acting in language models.
\newblock \emph{arXiv preprint arXiv:2210.03629}, 2022.

\bibitem[Yuan et~al.(2024)Yuan, Chen, Wang, Fung, Peng, and Ji]{yuan2024craft}
Lifan Yuan, Yangyi Chen, Xingyao Wang, Yi Fung, Hao Peng, and Heng Ji.
\newblock Craft: Customizing llms by creating and retrieving from specialized toolsets.
\newblock In \emph{ICLR}, 2024.

\bibitem[Yue et~al.(2026)Yue, Somasekharan, Zhang, Cao, Chen, Di, and Pan]{yue2026foam}
Ling Yue, Nithin Somasekharan, Tingwen Zhang, Yadi Cao, Zhangze Chen, Shimin Di, and Shaowu Pan.
\newblock Foam-agent: A large language model-based multi-agent framework for automating computational fluid dynamics workflows.
\newblock \emph{Computer Methods in Applied Mechanics and Engineering}, 2026.

\bibitem[Zeng et~al.(2026)Zeng, Lv, Hou, Du, Zheng, Chen, Yin, Ge, Huang, Xie, et~al.]{zeng2026glm}
Aohan Zeng, Xin Lv, Zhenyu Hou, Zhengxiao Du, Qinkai Zheng, Bin Chen, Da Yin, Chendi Ge, Chenghua Huang, Chengxing Xie, et~al.
\newblock Glm-5: from vibe coding to agentic engineering.
\newblock \emph{arXiv preprint arXiv:2602.15763}, 2026.

\bibitem[Zhang et~al.(2025{\natexlab{a}})Zhang, Xiang, Yu, Teng, Chen, Chen, Zhuge, Cheng, Hong, Wang, et~al.]{zhang2025aflow}
Jiayi Zhang, Jinyu Xiang, Zhaoyang Yu, Fengwei Teng, Xionghui Chen, Jiaqi Chen, Mingchen Zhuge, Xin Cheng, Sirui Hong, Jinlin Wang, et~al.
\newblock Aflow: Automating agentic workflow generation.
\newblock In \emph{ICLR}, 2025{\natexlab{a}}.

\bibitem[Zhang et~al.(2026{\natexlab{a}})Zhang, Hu, Lu, Lange, and Clune]{zhang2026darwin}
Jenny Zhang, Shengran Hu, Cong Lu, Robert Lange, and Jeff Clune.
\newblock Darwin g{\"o}del machine: Open-ended evolution of self-improving agents.
\newblock In \emph{ICLR}, 2026{\natexlab{a}}.

\bibitem[Zhang et~al.(2026{\natexlab{b}})Zhang, Hu, Upasani, Ma, Hong, Kamanuru, Rainton, Wu, Ji, Li, et~al.]{zhang2026agentic}
Qizheng Zhang, Changran Hu, Shubhangi Upasani, Boyuan Ma, Fenglu Hong, Vamsidhar Kamanuru, Jay Rainton, Chen Wu, Mengmeng Ji, Hanchen Li, et~al.
\newblock Agentic context engineering: Evolving contexts for self-improving language models.
\newblock In \emph{ICLR}, 2026{\natexlab{b}}.

\bibitem[Zhang et~al.(2024)Zhang, Ruan, Fan, and Roychoudhury]{zhang2024autocoderover}
Yuntong Zhang, Haifeng Ruan, Zhiyu Fan, and Abhik Roychoudhury.
\newblock Autocoderover: Autonomous program improvement.
\newblock In \emph{ACM SIGSOFT International Symposium on Software Testing and Analysis}, 2024.

\bibitem[Zhang et~al.(2025{\natexlab{b}})Zhang, Li, Long, Zhang, Lin, Yang, Xie, Yang, Liu, Lin, et~al.]{zhang2025qwen3}
Yanzhao Zhang, Mingxin Li, Dingkun Long, Xin Zhang, Huan Lin, Baosong Yang, Pengjun Xie, An Yang, Dayiheng Liu, Junyang Lin, et~al.
\newblock Qwen3 embedding: Advancing text embedding and reranking through foundation models.
\newblock \emph{arXiv preprint arXiv:2506.05176}, 2025{\natexlab{b}}.

\bibitem[Zhao et~al.(2024)Zhao, Huang, Xu, Lin, Liu, and Huang]{zhao2024expel}
Andrew Zhao, Daniel Huang, Quentin Xu, Matthieu Lin, Yong-Jin Liu, and Gao Huang.
\newblock Expel: Llm agents are experiential learners.
\newblock In \emph{AAAI}, 2024.

\bibitem[Zheng et~al.(2025)Zheng, Fatemi, Jin, Wang, Gandhi, Song, Gu, Srinivasa, Liu, Neubig, et~al.]{zheng2025skillweaver}
Boyuan Zheng, Michael~Y Fatemi, Xiaolong Jin, Zora~Zhiruo Wang, Apurva Gandhi, Yueqi Song, Yu Gu, Jayanth Srinivasa, Gaowen Liu, Graham Neubig, et~al.
\newblock Skillweaver: Web agents can self-improve by discovering and honing skills.
\newblock \emph{arXiv preprint arXiv:2504.07079}, 2025.

\end{thebibliography}
}

\clearpage
\onecolumn
\appendix
\pdfbookmark[0]{Supplementary Material}{supplement}
\begin{center}
    {\Large\bfseries\papertitle\par}
    \vspace{0.5em}
    {\large Supplementary Material\par}
\end{center}

\section{More Implementation Details}
\label{appendix:implementation}
In this section, we provide additional implementation details on the simulation environment, execution budgets, and tool validation.

\subsection{Simulation Environment}
Following Foam-Agent~\cite{yue2026foam}, we conduct CFD simulations using OpenFOAM Foundation v10 in Docker containers and adopt its reference library of 248 cases for hierarchical skill induction.
Specifically, the library covers diverse CFD scenarios, including single-phase flows, compressible flows and shocks, multiphase and free-surface flows, heat transfer and natural convection, combustion and reacting flows, and rotating machinery and mixing.
For evaluation, we adopt the harness obtained after four evolution iterations and keep its skills and tools fixed throughout task execution.

\subsection{Evaluation Set}
Following Foam-Agent, we evaluate FoamRSI on the 110 tasks in FoamBench, which are grouped into seven physical categories in Table~\ref{tab:evaluation_set}.

\begin{table}[ht]
\centering
\caption{Distribution of evaluation tasks across seven physical categories.}
\label{tab:evaluation_set}
\tablestyle{10pt}{1.5}
\begin{tabular}{lr}
\toprule
Physical Category & Number of Tasks \\
\midrule
Shallow Water / Geophysical & 10 \\
Combustion / Reactive Flow & 10 \\
Multiphase / Free Surface & 10 \\
Shock Dynamics & 10 \\
Turbulent Flow & 20 \\
Laminar Flow & 30 \\
Heat Transfer & 20 \\
\midrule
Total & 110 \\
\bottomrule
\end{tabular}
\end{table}

\subsection{Evolution Set}
To support harness evolution, six CFD domain experts construct a training set of 36 tasks based on the 248-case OpenFOAM reference library.
Specifically, the experts define the geometry and mesh, specify the physical models and field conditions, and select the solver and time controls for each task, as summarized in Table~\ref{tab:evolution_set}.
Each task includes a natural-language specification, a reference case, and configuration checks.
Table~\ref{tab:evolution_solvers} reports the task distribution across various OpenFOAM solvers, covering different flow models and solution procedures.

\begin{table}[ht]
\centering
\caption{Configuration dimensions specified by experts for constructing evolution tasks.}
\label{tab:evolution_set}
\tablestyle{12pt}{1.3}
\begin{tabular}{ll}
\toprule
Design Aspect & Configuration \\
\midrule
\multirow{2}{*}{Geometry and Mesh}
& Geometry \\
& Mesh \\
\midrule
\multirow{3}{*}{Physics Specification}
& Flow Model \\
& Initial Conditions \\
& Boundary Conditions \\
\midrule
\multirow{3}{*}{Solver Configuration}
& Solver \\
& Time Controls \\
& Output Interval \\
\bottomrule
\end{tabular}
\end{table}

\begin{table}[ht]
\centering
\caption{Distribution of evolution tasks across OpenFOAM solvers.}
\label{tab:evolution_solvers}
\tablestyle{12pt}{1.3}
\begin{tabular}{lr}
\toprule
Solver & Number of Tasks \\
\midrule
\texttt{rhoCentralFoam} & 8 \\
\texttt{pimpleFoam} & 6 \\
\texttt{buoyantFoam} & 4 \\
\texttt{interFoam} & 4 \\
\texttt{rhoSimpleFoam} & 4 \\
\texttt{shallowWaterFoam} & 4 \\
\texttt{pisoFoam} & 3 \\
\texttt{reactingFoam} & 3 \\
\midrule
Total & 36 \\
\bottomrule
\end{tabular}
\end{table}

\subsection{Evaluation and Evolution Settings}
We summarize the configurations for task evaluation and evolution sessions in Table~\ref{tab:execution_settings}.
Specifically, both stages allow up to 80 interaction turns, with a context window of 128,000 tokens and a maximum output of 16,384 tokens per model request. For evolution, we adopt Claude Code~\cite{anthropic2025claudecode} as the agent scaffold with automatic context compaction. During the trajectory generation process, we evenly distribute the training tasks among Qwen3.8-Max~\cite{qwen38}, GLM-5.3~\cite{zeng2026glm}, and DeepSeek-V4.1-Flash~\cite{xu2026deepseek} and keep the assignment fixed across iterations to evaluate the effectiveness of harness evolution.

\begin{table}[t]
\centering
\caption{Configurations for task evaluation and harness evolution.}
\label{tab:execution_settings}
\tablestyle{10pt}{1.5}
\begin{tabular}{llc}
\toprule
Stage & Setting & Value \\
\midrule
\multirow{4}{*}{Evaluation}
& Maximum interaction turns & 80 \\
& Timeout per task (s) & 3,600 \\
& Context window (tokens) & 128,000 \\
& Maximum output per request (tokens) & 16,384 \\
\midrule
\multirow{7}{*}{Evolution}
& Agent scaffold & Claude Code \\
& Maximum interaction turns & 80 \\
& Timeout per stage session (s) & 7,200 \\
& Context window (tokens) & 128,000 \\
& Maximum output per request (tokens) & 16,384 \\
& History management & Automatic context compaction \\
& Compaction threshold (tokens) & 80,000 \\
\bottomrule
\end{tabular}
\end{table}

\subsection{Tool Integration}
We extend mini-SWE-agent~\cite{yang2024swe} to support evolved tools alongside its existing Bash interface.
Specifically, each tool is implemented as a standalone Python script with a registered name, description, and argument schema.
During task execution, the agent invokes these tools through structured calls, which are executed in the simulation container, with their outputs returned as tool observations.
Before integration, new and modified tools undergo syntax and interface checks, followed by isolated execution tests.

\subsection{Case Description and Clustering}
We employ DeepSeek-V4.1-Flash to generate captions describing the physical scenarios and simulation setups of reference cases.
Specifically, the captions are encoded into 1,024-dimensional vectors using Qwen3-Embedding-0.6B~\cite{zhang2025qwen3}, followed by $L_2$ normalization.
Based on cosine similarity, we construct a weighted $k$-nearest-neighbor graph~\cite{von2007tutorial} with $k=20$ to capture semantic relationships between cases.
After that, Louvain community detection~\cite{blondel2008fast} is adopted to group cases with similar physical scenarios and simulation setups.

\newpage

\section{More Analytic and Ablation Studies}
\label{appendix:more_analyses}
In this section, we provide more analytic experiments and ablation studies to investigate the effectiveness of FoamRSI.

\subsection{Ablation Studies on Coordinated Consolidation}
To verify the effectiveness of coordinated consolidation, we compare three evolution strategies using Qwen3.8-Max on FoamBench.
Specifically, ``Joint Evolution'' uses a single agent session to update skills and tools together, while ``w/o Consolidation'' evolves them separately and directly combines their updates.
The default strategy separately evolves skills and tools and then aligns their updates through coordinated consolidation.
The comparisons are presented in Table~\ref{tab:consolidation_ablation}.

\begin{table}[ht]
\centering
\caption{Ablation studies on coordinated consolidation. Token usage is reported in millions (M).}
\label{tab:consolidation_ablation}
\tablestyle{14pt}{1.3}
\begin{tabular}{lcc}
\toprule
Variants & Success Rate (\%) & Token Usage (M) \\
\midrule
Joint Evolution & 71.8 & 1.0 \\
w/o Consolidation & 73.6 & 1.0 \\
Default & 80.0 & 0.7 \\
\bottomrule
\end{tabular}
\end{table}

\subsection{Analytic Study on Evolution Token Usage}
To investigate the cost of harness construction, we report total token usage for each stage in Table~\ref{tab:evolution_token_usage}.
Caption generation and hierarchical skill induction are counted once, while trajectory generation and the stages in Section 3.3 are accumulated across all evolution iterations.
Caption generation is counted separately from skill induction to avoid duplicate accounting.
The statistics exclude task execution on the evaluation set.

\begin{table}[htbp]
\centering
\caption{Token usage across harness construction stages, reported in millions (M).}
\label{tab:evolution_token_usage}
\tablestyle{10pt}{1.3}
\begin{tabular}{llc}
\toprule
Phase & Stage & Token Usage (M) \\
\midrule
\multirow{2}{*}{Initialization}
& Caption Generation & 10.5 \\
& Hierarchical Skill Induction & 14.9 \\
\midrule
\multirow{4}{*}{Evolution}
& Trajectory Generation & 20.0 \\
& Resolution-aware Trajectory Reflection & 9.5 \\
& Collaborative Harness Evolution & 3.6 \\
& Coordinated Consolidation & 1.4 \\
\bottomrule
\end{tabular}
\end{table}

\subsection{Analytic Study on Skill Initialization Strategies}
\label{appendix:skill_initialization}
To investigate the effectiveness of hierarchical skill induction, we compare different initialization strategies using Qwen3.8-Max.
Specifically, we consider two simple alternatives:
i) Direct Induction, which asks the LLM to inspect all case captions and directly induce general and domain skills;
ii) Random Grouping, which randomly divides the reference cases into 15 groups, induces a skill for each group, and then consolidates shared software knowledge into a general skill.
Note that all variants are evaluated without subsequent skill or tool evolution.
From the results in Table~\ref{tab:skill_initialization}, we observe that hierarchical skill induction achieves the highest success rate, suggesting the benefit of organizing related cases for skill induction.
Furthermore, random grouping performs worse than the vanilla harness, suggesting that grouping unrelated cases together may undermine the effectiveness of the induced skills.

\begin{table}[htbp]
\centering
\caption{Analytic study on skill initialization strategies. Token usage is reported in millions (M).}
\label{tab:skill_initialization}
\tablestyle{14pt}{1.3}
\begin{tabular}{lcc}
\toprule
Variants & Success Rate (\%) & Token Usage (M) \\
\midrule
Vanilla & 55.5 & 0.0 \\
Direct Induction & 57.3 & 17.9 \\
Random Grouping & 50.0 & 28.8 \\
Default & 64.5 & 25.4 \\
\bottomrule
\end{tabular}
\end{table}

\subsection{Analytic Study on Evolved Skills and Tools}
To illustrate the capabilities acquired through harness evolution, we present the agent tools and skills obtained in a single evolution run in Tables~\ref{tab:evolved_agent_tools} and~\ref{tab:evolved_skills}, respectively.
Specifically, the general and domain skills provide complementary software and domain knowledge, while the tools support configuration, execution, and validation of CFD cases.

\begin{table}[ht]
\centering
\caption{Example of agent tools developed by FoamRSI in a single evolution run and their core functions.}
\label{tab:evolved_agent_tools}
\tablestyle{8pt}{1.3}
\begin{tabular}{lp{0.70\textwidth}}
\toprule
Tool & Core Function \\
\midrule
Configuration Editor
& Modify and verify dictionary entries while identifying potentially related settings. \\
\midrule
Reference Auditor
& Compare working and reference cases to identify changes and gaps in validation coverage. \\
\midrule
Execution Monitor
& Summarize simulation progress, solver errors, and missing outputs. \\
\midrule
Case Cleaner
& Preview and remove selected time directories and logs while preserving essential case files. \\
\midrule
Entry Locator
& Locate configuration entries and retrieve their dictionary paths and values. \\
\midrule
Case Validator
& Invoke existing validation routines and summarize failures in mesh, execution, field, and dictionary checks. \\
\bottomrule
\end{tabular}
\end{table}

\begin{table}[ht]
\centering
\caption{Example of a skill set obtained by FoamRSI in a single evolution run, comprising one general skill and 12 domain skills.}
\label{tab:evolved_skills}
\tablestyle{5pt}{1.3}
\begin{tabular}{lp{0.65\textwidth}}
\toprule
Skill & Key Content \\
\midrule
\multicolumn{2}{c}{\cellcolor{gray!12}\textit{\textbf{General Skill}}} \\
\midrule
General Workflow
& Task interpretation, reference selection, tool usage, execution monitoring, and result verification. \\
\midrule
\multicolumn{2}{c}{\cellcolor{gray!12}\textit{\textbf{Domain Skills}}} \\
\midrule
Pipe and Shock Flows
& Mesh setup, prescribed and derived boundary values, and thermophysical configuration. \\
\midrule
External Aerodynamics
& Reference adaptation and simulation guidance for external aerodynamic flows. \\
\midrule
Pipe and Porous Flow
& Flow-rate post-processing, nonuniform field interpretation, and boundary checks. \\
\midrule
Rotor--Stator Mixing
& Reference adaptation and simulation guidance for rotor--stator mixing. \\
\midrule
Free-Surface and Shallow-Water Flow
& Background depth, local initialization, and outlet boundary conditions. \\
\midrule
Cavity and Non-Newtonian Flow
& Cavity and channel flows, geometry scaling, rheological models, and viscosity configuration. \\
\midrule
Buoyancy and Heat Transfer
& Buoyancy, conjugate heat transfer, spray coupling, and thermal boundary conditions. \\
\midrule
Multiphase Free-Surface Flow
& Phase properties, field initialization, adaptive time stepping, and dynamic meshes. \\
\midrule
Combustion
& Species specification, consistency of reaction mechanisms and physical fields, and heat-release outputs. \\
\midrule
Wall Films and Cavitation
& Reference adaptation for wall films and cavitating throttling flows. \\
\midrule
Mesh Generation
& Reference mesh-generation workflows and case adaptation. \\
\midrule
Multiphase Columns and Beds
& Simulation guidance for multiphase columns, beds, and pipes. \\
\bottomrule
\end{tabular}
\end{table}

\clearpage
\section{Agent Templates}
\label{appendix:templates}
In this section, we present simplified templates describing the roles, tasks, inputs, and outputs of the agents used in FoamRSI.

\subsection{Hierarchical Skill Induction Templates}
FoamRSI first describes and clusters reference cases, then distills domain skills and induces shared software knowledge into a general skill.
The generated case captions are clustered and supplied with the corresponding reference cases for domain skill induction, whose outputs are then used for general skill induction.
The following templates specify case description, domain skill induction, and general skill induction.

\begin{tcolorbox}[
    title={Case Description Template},
    colback=gray!5,
    colframe=black!60,
    fonttitle=\bfseries,
    breakable
]
\textbf{Role}

You are an OpenFOAM case analyst documenting simulation configurations from source files.

\vspace{0.6em}\textbf{Task}

Your task is to generate a caption for each reference case, describing its physical problem, solver and modeling approach, geometry, and boundary conditions based on the source files.

\vspace{0.6em}\textbf{Input}

\noindent [Reference Cases]\par

\vspace{0.6em}\textbf{Output}

\noindent [Case Captions]: Descriptions of the physical problem, solver and modeling approach, geometry, and boundary conditions of each reference case.\par

\end{tcolorbox}

\begin{tcolorbox}[
    title={Domain Skill Induction Template},
    colback=gray!5,
    colframe=black!60,
    fonttitle=\bfseries,
    breakable
]
\textbf{Role}

You are an OpenFOAM domain specialist documenting how to adapt reference cases.

\vspace{0.6em}\textbf{Task}

Your task is to distill a domain skill for each case cluster using its case captions and reference files, describing applicability, adaptation procedures, and necessary checks.

\vspace{0.6em}\textbf{Input}

\noindent [Clustering Results]\par
\noindent [Case Captions within Each Cluster]\par
\noindent [Reference Cases within Each Cluster]\par

\vspace{0.6em}\textbf{Output}

\noindent [Domain Skills]: Domain-specific guidance in Markdown for each case cluster, including applicability, adaptation procedures, necessary checks, and recommended reference cases.\par

\end{tcolorbox}

\begin{tcolorbox}[
    title={General Skill Induction Template},
    colback=gray!5,
    colframe=black!60,
    fonttitle=\bfseries,
    breakable
]
\textbf{Role}

You are an OpenFOAM workflow specialist synthesizing reusable general skills.

\vspace{0.6em}\textbf{Task}

Your task is to induce a shared workflow from the domain skills, covering task interpretation, reference selection, configuration, execution, repair, verification, and completion.

\vspace{0.6em}\textbf{Input}

\noindent [Domain Skills]\par
\noindent [Reference Cases Associated with Domain Skills]\par

\vspace{0.6em}\textbf{Output}

\noindent [General Skill]: Shared software knowledge in Markdown, including the general workflow, necessary checks, and completion criteria.\par

\end{tcolorbox}

\subsection{Resolution-aware Trajectory Reflection Templates}
The reflection agent first reviews individual trajectories and then separately consolidates successful and failed execution experience to guide harness evolution.
Trajectory experience is grouped by outcome into experience of successful and failed trajectories.
The following templates specify individual trajectory review and reflection on successful and failed executions.

\begin{tcolorbox}[
    title={Individual Trajectory Reflection Template},
    colback=gray!5,
    colframe=black!60,
    fonttitle=\bfseries,
    breakable
]
\textbf{Role}

You are an OpenFOAM execution reviewer extracting reusable lessons from task trajectories.

\vspace{0.6em}\textbf{Task}

Your task is to analyze the trajectory and outcome to extract reusable lessons. For successful tasks, identify effective procedures and avoidable effort. For failed tasks, identify supported errors and missing knowledge, while keeping uncertain causes explicit.

\vspace{0.6em}\textbf{Input}

\noindent [CFD Task]\par
\noindent [Execution Trajectory with Outcome]\par
\noindent [Reference Cases and Case Captions]\par

\vspace{0.6em}\textbf{Output}

\noindent [Trajectory Experience]: Reusable knowledge and procedures extracted from the execution trajectory, together with the outcome, supporting evidence, applicability, and uncertainty.\par

\end{tcolorbox}

\begin{tcolorbox}[
    title={Successful Trajectory Reflection Template},
    colback=gray!5,
    colframe=black!60,
    fonttitle=\bfseries,
    breakable
]
\textbf{Role}

You are an OpenFOAM harness researcher identifying improvements from successful executions.

\vspace{0.6em}\textbf{Task}

Your task is to consolidate trajectory experience from successful executions and compare it with the current skills and tools. Identify reusable knowledge, effective procedures, and recurring or unnecessary operations to recommend improvements while preserving effective capabilities.

\vspace{0.6em}\textbf{Input}

\noindent [Experience of Successful Trajectories]\par
\noindent [Current Skills and Tools]\par
\noindent [Reference Cases and Case Captions]\par

\vspace{0.6em}\textbf{Output}

\noindent [Success-based Skill Recommendations]: Suggested knowledge and guidance updates supported by successful execution experience, with evidence, applicability, uncertainty, and potential risks.\par
\noindent [Success-based Tool Recommendations]: Suggested reusable operations or tool improvements supported by successful execution experience, with evidence, applicability, uncertainty, and potential risks.\par

\end{tcolorbox}

\begin{tcolorbox}[
    title={Failed Trajectory Reflection Template},
    colback=gray!5,
    colframe=black!60,
    fonttitle=\bfseries,
    breakable
]
\textbf{Role}

You are an OpenFOAM harness researcher identifying improvements from failed executions.

\vspace{0.6em}\textbf{Task}

Your task is to consolidate trajectory experience from failed executions and compare it with the current skills and tools. Identify evidence-supported errors in task interpretation, configuration, execution, or verification and the knowledge or operations needed to address them.

\vspace{0.6em}\textbf{Input}

\noindent [Experience of Failed Trajectories]\par
\noindent [Current Skills and Tools]\par
\noindent [Reference Cases and Case Captions]\par

\vspace{0.6em}\textbf{Output}

\noindent [Failure-based Skill Recommendations]: Suggested knowledge and guidance updates addressing failures, with supporting evidence, applicability, uncertainty, and potential risks.\par
\noindent [Failure-based Tool Recommendations]: Suggested reusable operations or tool improvements addressing failures, with supporting evidence, applicability, uncertainty, and potential risks.\par

\end{tcolorbox}

\subsection{Collaborative Harness Evolution Templates}
FoamRSI separately refines skills and develops reusable tools from reflection recommendations, then aligns their updates through coordinated consolidation.
The updated harness supplies the current skills and tools for the next iteration.
The following templates specify skill evolution, tool evolution, and coordinated consolidation.

\begin{tcolorbox}[
    title={Skill Evolution Template},
    colback=gray!5,
    colframe=black!60,
    fonttitle=\bfseries,
    breakable
]
\textbf{Role}

You are an OpenFOAM skill editor refining domain knowledge and software guidance.

\vspace{0.6em}\textbf{Task}

Your task is to refine general and domain skills using reflection recommendations and execution evidence. Revise applicability, configuration guidance, operation dependencies, and verification procedures while preserving effective knowledge. Keep recommended cases and the domain index consistent with the revised skills.

\vspace{0.6em}\textbf{Input}

\noindent [Success-based Skill Recommendations]\par
\noindent [Failure-based Skill Recommendations]\par
\noindent [Trajectory Experience]\par
\noindent [CFD Task]\par
\noindent [Current Skills and Tools]\par
\noindent [Reference Cases and Case Captions]\par

\vspace{0.6em}\textbf{Output}

\noindent [Revised Skills]: Updated knowledge and procedural guidance, with a consistent domain index.\par
\noindent [Skill Change Summary]: Implemented skill changes, their supporting evidence, and intended effects.\par

\end{tcolorbox}

\begin{tcolorbox}[
    title={Tool Evolution Template},
    colback=gray!5,
    colframe=black!60,
    fonttitle=\bfseries,
    breakable
]
\textbf{Role}

You are an OpenFOAM software engineer developing reusable agent tools.

\vspace{0.6em}\textbf{Task}

Your task is to develop or refine tools for recurring or error-prone operations identified through reflection. Define their invocation conditions, inputs, outputs, and failure handling, reusing existing utilities where appropriate. Validate the tools through tests covering normal execution and failure cases.

\vspace{0.6em}\textbf{Input}

\noindent [Success-based Tool Recommendations]\par
\noindent [Failure-based Tool Recommendations]\par
\noindent [Trajectory Experience]\par
\noindent [CFD Task]\par
\noindent [Current Skills and Tools]\par
\noindent [Reference Cases and Case Captions]\par

\vspace{0.6em}\textbf{Output}

\noindent [Revised Tools]: Implemented tools with callable interfaces and tests covering supported operations and failure handling.\par
\noindent [Tool Change Summary]: Implemented tool changes, their supporting evidence, and intended effects.\par

\end{tcolorbox}

\begin{tcolorbox}[
    title={Coordinated Consolidation Template},
    colback=gray!5,
    colframe=black!60,
    fonttitle=\bfseries,
    breakable
]
\textbf{Role}

You are an OpenFOAM harness integrator aligning skills with agent tools.

\vspace{0.6em}\textbf{Task}

Your task is to align the revised skills and tools into a coherent harness. Connect validated tool capabilities to the relevant skill procedures, resolve conflicting instructions, and remove duplicate operations while preserving necessary knowledge and checks.

\vspace{0.6em}\textbf{Input}

\noindent [Revised Skills]\par
\noindent [Revised Tools]\par
\noindent [Skill Change Summary]\par
\noindent [Tool Change Summary]\par

\vspace{0.6em}\textbf{Output}

\noindent [Updated Harness]: Aligned general and domain skills and agent tools, with consistent instructions and interfaces for the next iteration.\par

\end{tcolorbox}

\end{document}